\documentclass[pdflatex,sn-basic,Numbered]{sn-jnl}

\usepackage{graphicx}%
\usepackage{multirow}%
\usepackage{amsmath,amssymb,amsfonts}%
\usepackage{amsthm}%
\usepackage{booktabs}%

\begin{document}

\title[PelviSDF: Pelvic SDFs for Haptics and Surgical Planning]{PelviSDF: Pelvic
Bone Signed Distance Fields from CT for Real-Time Haptics and Surgical Planning}

\author*[1]{\fnm{Ioanna} \sur{Stagona}}\email{ioannastagona1@gmail.com}

\author[1]{\fnm{Konstantinos} \sur{Moustakas}}\email{moustakas@ece.upatras.gr}

\affil*[1]{\orgdiv{Department of Electrical and Computer Engineering},
\orgname{University of Patras}, \orgaddress{\city{Patras}, \country{Greece}}}

\abstract{\textbf{Purpose:} Pelvic CT segmentation models output voxel masks,
whereas haptic simulation and surgical planning need distance and surface-normal
queries at arbitrary points. We present PelviSDF, a network predicting dense signed
distance fields (SDFs) for the sacrum and hip bones from pelvic CT.

\textbf{Methods:} A VISTA3D segmentation locates each bone. A trainable U-Net
decoder on a fine-tuned, then frozen, VISTA3D SegResNet encoder then predicts the field inside
that region. Training and evaluation use the CTPelvic1K CLINIC subset (103
cases, 72/20/11 split). The Euclidean distance transform (EDT) of the same
segmentation gives the VISTA3D\,+\,EDT baseline, so both methods start from one
localization.

\textbf{Results:} Reconstruction Dice reaches 0.958, 0.985, and 0.987 for the
sacrum, right hip, and left hip, against 0.928, 0.957, and 0.957 for
VISTA3D\,+\,EDT. Across the test patients, PelviSDF deviates from exact
mesh search by 0.158\,N (mean force) and
5.3$^\circ$ (mean angle). A query takes 1.2\,$\mu$s, against 4,987\,$\mu$s for exact
mesh search and 25.7\,$\mu$s for the same search through a
bounding-volume hierarchy (BVH). VISTA3D\,+\,EDT gives
a similar force deviation but 17.8$^\circ$ of angular deviation. In an
iliosacral (IS) screw corridor search over 22 sides, both fields find 7 of 13
feasible corridors, and only VISTA3D\,+\,EDT accepts infeasible ones.

\textbf{Conclusion:} One predicted field serves surface reconstruction, haptic
force rendering, and geometric surgical planning.}


\maketitle

\section{Introduction}\label{sec:intro}

Percutaneous iliosacral (IS) screw fixation requires a screw to remain
inside a narrow patient-specific osseous corridor bounded by critical
sacral and iliac structures~\cite{routt1997iliosacral,trikha2019safecorridor}.
CT-guided planning reduces misplacement compared with fluoroscopy-only
planning~\cite{zhao2022preoperative}, and atlas-based methods plan pelvic screw
trajectories automatically from preoperative CT~\cite{goerres2017planning,han2019atlas}.
Haptic simulators provide force-feedback training, including for bone
surgery~\cite{morris2006visuohaptic,azher2024haptics}. Standard CT pipelines convert
voxel masks to triangle meshes. Exact mesh search for the triangle closest to the
probe then costs $O(N_{\triangle})$ per query, where $N_{\triangle}$ is the
number of triangles, between 62,000 and 313,000 per bone in our meshes. A signed distance field (SDF) approximates the
same query in $O(1)$ by trilinear interpolation, and its gradient gives the force
direction without any mesh search. We predict the field directly from clinical CT.

We present PelviSDF, which couples a frozen VISTA3D encoder~\cite{he2025vista3d}
with a trainable decoder to produce sacrum, right-hip and left-hip SDFs on a dense
voxel grid. The contributions are:
(i) a CT-to-SDF cascade, in which a VISTA3D segmentation locates each bone and
the decoder predicts the distance field inside that region;
(ii) a comparison against VISTA3D\,+\,EDT, the distance transform of that same segmentation,
which isolates what the learned field adds;
(iii) a haptic benchmark that compares each field with
exact mesh search and measures speed
against the same search accelerated by a bounding-volume hierarchy (BVH);
and (iv) an IS corridor search that queries the predicted SDF volumes directly,
without intermediate surface extraction.

\section{Related Work}\label{sec:related}

\paragraph{Pelvic bone segmentation.}
3D CT segmentation ranges from task-specific networks such as
nnU-Net~\cite{isensee2021nnunet} to foundation models such as
VISTA3D~\cite{he2025vista3d} and TotalSegmentator~\cite{wasserthal2023totalsegmentator},
and dedicated pelvic models~\cite{liu2023pelvic} address trauma-specific structures
such as fracture fragments. All of these methods produce voxel masks, which need
mesh extraction before any geometric distance query.

\paragraph{Implicit representations for anatomy.}
DeepSDF~\cite{park2019deepsdf} established the principle of learning a
continuous signed distance function as a compact shape representation.
Occupancy networks~\cite{mescheder2019occupancy} instead learn a
binary inside/outside function. In medical imaging, implicit
representations have been applied to multi-organ surface reconstruction
from volumetric data~\cite{zarin2025implmore} and to vascular network
reconstruction using SDF priors~\cite{esposito2025vesselsdf}. These works show
that implicit fields represent fine surface geometry with fewer discretization
artifacts than binary masks. A related effect appears in segmentation, where predicting
a signed distance map instead of a mask yields smoother and more shape-consistent
surfaces~\cite{xue2020shapeaware}. PelviSDF yields a dense SDF volume
in one forward pass, without any per-case optimization step.

\paragraph{Haptic rendering of anatomical surfaces.}
Penalty-based contact models~\cite{salisbury1995haptic} compute a
contact force proportional to probe penetration depth, directed along
the local surface normal. Exact triangle-based evaluation locates the closest
surface element, and direct exhaustive search costs $O(N_{\triangle})$ per
query. BVHs reduce this cost to roughly logarithmic in
the number of triangles and are standard in collision detection and haptic
rendering~\cite{ericson2004collision}.
Voxel-based methods~\cite{mcneely1999voxelbased} replace mesh search with
grid lookups, at the cost of losing subvoxel resolution and smooth gradients.
Precomputed SDF grids with trilinear interpolation recover subvoxel precision
and smooth gradients at $O(1)$ cost, and distance fields have long served
collision detection and haptic contact~\cite{frisken2000adf,barbic2008sixdof}.
Prior work demonstrated this for
analytically defined or per-mesh fitted SDFs~\cite{vlachos2024pandis}. PelviSDF
applies the same principle to SDFs predicted from CT, for patient-specific
anatomy without any per-case fitting step.

\section{Method}\label{sec:method}

\subsection{Dataset}\label{sec:method:data}

All experiments use the public CTPelvic1K
dataset~\cite{liu2021ctpelvic1k,ctpelvic1kzenodo}: the CLINIC subset of 103
trauma cases (data use and ethics in the Declarations), split into 72 training,
20 validation, and 11 test cases, and 14 CLINIC-metal scans with metal
implants, used for testing only. Of the annotated lumbar spine and pelvic
bones, only the sacrum (label~1), right hip (label~2), and left hip (label~3)
are used. No test case is used for hyperparameter or checkpoint selection.
Training cases have an in-plane spacing of $0.74 \pm 0.12$\,mm and a slice
thickness of $1.21 \pm 0.43$\,mm.

\subsection{SDF Target Generation}\label{sec:method:sdf_target}

For each bone mask, a signed Euclidean distance transform is computed at
native spacing before downsampling, preserving foramina and thin cortical
ridges. A bone-centered crop padded by 15\% is resampled to $128^3$,
truncated to $[-T,T]$ with $T=8$\,mm, and normalized to $[-1,1]$.
Surface normals are derived from SDF gradients. Spatial and intensity
augmentations are applied during training.

\subsection{Network Architecture}\label{sec:method:arch}

\begin{figure}[htb]
  \centering
  \includegraphics[width=\textwidth]{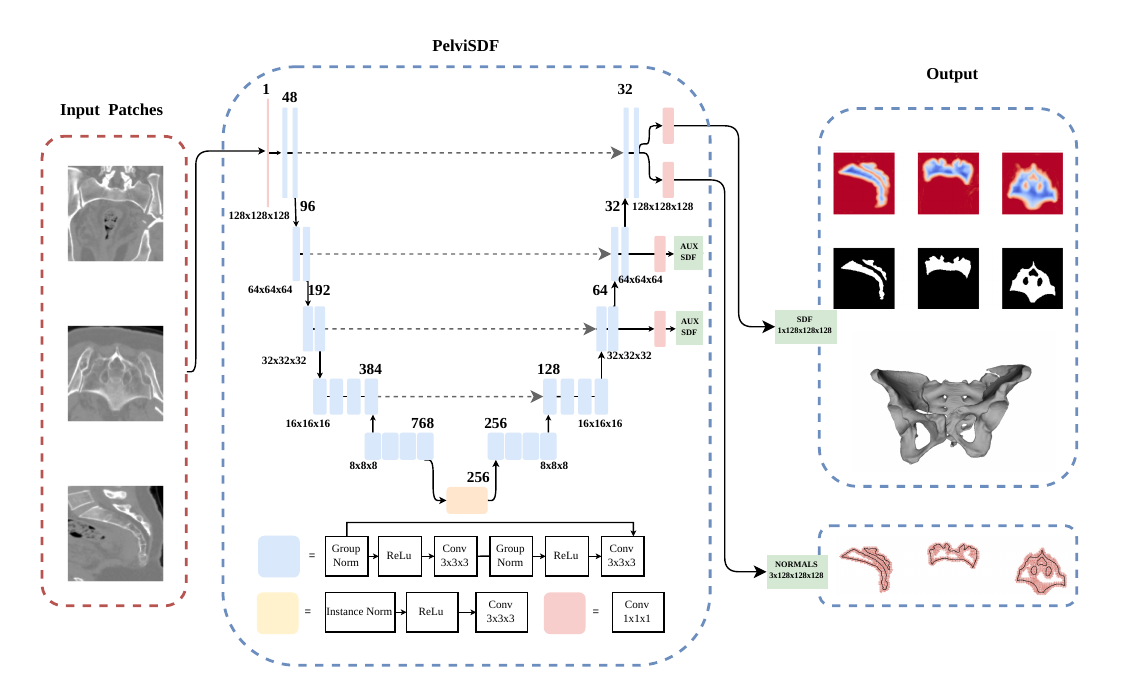}
  \caption{Overview of PelviSDF. A frozen VISTA3D SegResNet encodes a $128^3$ CT
           crop, and a trainable U-Net decoder with auxiliary SDF heads at $64^3$
           and $32^3$ predicts a signed distance field ($1\times128^3$) and a unit-normal
           field ($3\times128^3$) per bone. Marching Cubes on the
           zero level set yields the surface mesh. The normal field is auxiliary:
           all haptic forces use the SDF gradient.}
  \label{fig:arch}
\end{figure}

PelviSDF uses a frozen VISTA3D SegResNet encoder~\cite{he2025vista3d}
as a CT feature extractor and attaches a trainable U-Net
decoder~\cite{ronneberger2015unet}. The encoder is first adapted for
pelvic segmentation on the same 72/20/11 split, with test cases held out
in both stages, and then frozen during SDF training, limiting trainable
parameters on the small dataset. The encoder progressively downsamples the
$128^3$ input into a multi-scale feature pyramid. The decoder upsamples the
bottleneck representation and receives same-scale encoder features through skip
connections, combining coarse anatomical context with fine cortical detail. Its
final heads predict a normalized SDF and a surface unit-normal field, while
auxiliary SDF heads at $64^3$ and $32^3$ provide coarse-to-fine deep
supervision~\cite{lee2015deeplysupervised}. Three bone-specific
decoders are trained sequentially: sacrum from scratch, right hip
initialized from the sacrum checkpoint, and left hip initialized from the
right-hip checkpoint. Figure~\ref{fig:arch} illustrates the pipeline.

\subsection{Inference: Localization by VISTA3D}\label{sec:method:inference}

The decoder works on one $128^3$ patch per bone, so a patch has to be placed
before the SDF can be predicted. At test time, that placement comes from the
VISTA3D segmentation of the same CT, not from the annotation. The predicted sacrum, right hip,
and left hip labels give the localization of each bone. The crop is the bounding
box of the predicted label padded by 15\% per axis, the rule used for the
training crops. The
annotation is used only to score the prediction. The same VISTA3D segmentation also
provides the VISTA3D\,+\,EDT baseline, so both methods start from an identical
localization and differ only in what is predicted inside the region.

\subsection{Training}\label{sec:method:training}

The full-resolution objective combines weighted SDF regression, surface
calibration, occupancy supervision, eikonal regularization, and three
normal-related terms: SDF-gradient alignment, predicted-normal directional
consistency, and unit-normal regularization. The distance constants are set from
the physical scales of the downstream tasks and stay unchanged for all test
cases. The $T=8$\,mm truncation exceeds the 5.6\,mm depth the corridor search
requires along the screw axis (3.6\,mm screw radius plus 2.0\,mm safety margin,
Section~\ref{sec:exp:corridor}), while limiting far-field regression. Optimization uses
Adam~\cite{kingma2015adam} with initial learning rate $10^{-4}$ and weight
decay $10^{-4}$. A ReduceLROnPlateau scheduler halves the rate after 15
epochs without improvement on validation surface-band $\ell_1$ error, and
early stopping applies at 30 epochs without improvement. Training uses batch
size 1 and mixed precision on one NVIDIA RTX 2060 SUPER (8\,GB), about 3.5\,h
in total for the three decoders.

Let $\hat{\varphi}$ and $\hat{\varphi}^{*}$ denote the predicted and
ground-truth normalized SDFs. The
three supervision bands are
\begin{align}
\mathcal{B}_{0} &= \{\mathbf{x}: |\hat{\varphi}^{*}(\mathbf{x})| < 0.20\}, \nonumber\\
\mathcal{B}_{s} &= \{\mathbf{x}: |\hat{\varphi}^{*}(\mathbf{x})| < 0.375\}, \nonumber\\
\mathcal{B}_{n} &= \{\mathbf{x}: |\hat{\varphi}^{*}(\mathbf{x})| < 0.625\},
\label{eq:bands}
\end{align}
corresponding to 1.6, 3.0, and 5.0\,mm. Weighted SDF
regression is
\begin{equation}
\mathcal{L}_{\mathrm{sdf}} =
\frac{\sum_{\mathbf{x}} w(\mathbf{x})
\ell_{\mathrm{H},0.05}\!\left(\hat{\varphi}(\mathbf{x}),
\hat{\varphi}^{*}(\mathbf{x})\right)}
{\sum_{\mathbf{x}}w(\mathbf{x})},
\quad
w(\mathbf{x}) =
\begin{cases}
6.0, & \mathbf{x}\in\mathcal{B}_{0},\\
2.0, & \mathbf{x}\in\mathcal{B}_{s}\setminus\mathcal{B}_{0},\\
0.3, & \mathrm{otherwise}.
\end{cases}
\label{eq:sdf_loss}
\end{equation}where $\ell_{\mathrm{H},\beta}$ denotes Smooth-$\ell_1$ (Huber) loss with
quadratic-to-linear transition $\beta$.
The surface term adds zero-level calibration. With
$r=\hat{\varphi}-\hat{\varphi}^{*}$, it is
\begin{equation}
\mathcal{L}_{\mathrm{surf}}
=2\!\left(\mathbb{E}_{\mathcal{B}_{0}}[r^{2}]
+0.5\,\mathbb{E}_{\mathcal{B}_{0}}[r]^{2}\right)
+\mathbb{E}_{\mathcal{B}_{s}}\!
\left[\ell_{\mathrm{H},0.03}(\hat{\varphi},\hat{\varphi}^{*})\right],
\label{eq:surface_loss}
\end{equation}
and occupancy supervision is
$\mathcal{L}_{\mathrm{occ}}=\mathrm{BCE}(-\hat{\varphi}/0.10,
\mathbf{1}[\hat{\varphi}^{*}<0];\mathcal{B}_{n})$. The eikonal term enforces
SDF-like metric behavior near the surface:
\begin{equation}
\mathcal{L}_{\mathrm{eik}}
=
\mathbb{E}_{\mathcal{B}_{s}}\!
\left[
\left(\lVert\nabla\hat{\varphi}\rVert_{\mathrm{mm}}-\frac{1}{T}\right)^2
\right].
\label{eq:eikonal_loss}
\end{equation}
Here $\lVert\cdot\rVert_{\mathrm{mm}}$ is the gradient magnitude in physical
units, per millimeter rather than per voxel. A field that is a true signed
distance satisfies $\lVert\nabla\hat{\varphi}\rVert_{\mathrm{mm}}=1/T$, because
$\hat{\varphi}$ is the distance divided by the truncation $T$.
Normal-related terms are evaluated only in the 5\,mm band $\mathcal{B}_{n}$,
where the ground-truth normal $\mathbf{n}^{*}$ is defined:
\begin{equation}
\begin{aligned}
\mathcal{L}_{\mathrm{ncon}}&=\mathbb{E}[1-\cos(\nabla\hat{\varphi},\mathbf{n}^{*})],\\
\mathcal{L}_{\mathrm{dir}}&=\tfrac12\mathbb{E}[1-\cos(\hat{\mathbf{n}},\mathbf{n}^{*})]
+\tfrac12\mathbb{E}[1-\cos(\hat{\mathbf{n}},\nabla\hat{\varphi})],\\
\mathcal{L}_{\mathrm{unit}}&=\mathbb{E}[|\lVert\hat{\mathbf{n}}\rVert_2-1|].
\end{aligned}
\label{eq:normal_loss}
\end{equation}
The total full-resolution objective is
\begin{equation}
\mathcal{L}_{128}
=
\mathcal{L}_{\mathrm{sdf}}
+\lambda_s\mathcal{L}_{\mathrm{surf}}
+\lambda_o\mathcal{L}_{\mathrm{occ}}
+\lambda_e\mathcal{L}_{\mathrm{eik}}
+\lambda_n\mathcal{L}_{\mathrm{ncon}}
+\lambda_d\mathcal{L}_{\mathrm{dir}}
+\lambda_u\mathcal{L}_{\mathrm{unit}},
\label{eq:total_loss}
\end{equation}
with $\lambda_s=1.0$, $\lambda_o=0.25$, $\lambda_e=0.01$,
$\lambda_n=0.50$, $\lambda_d=0.10$, and $\lambda_u=0.05$. For
deep supervision,
\begin{equation}
\mathcal{L}_{\mathrm{DS}}
=\mathcal{L}_{128}+0.5\,\mathcal{L}_{64}+0.25\,\mathcal{L}_{32},
\label{eq:deep_supervision}
\end{equation}
where the auxiliary losses are SDF-only losses on average-pooled SDF
targets.

\section{Experiments and Results}\label{sec:experiments}

\subsection{SDF Reconstruction Quality}\label{sec:exp:recon}

Reconstruction is evaluated on the 11-case test set. The surface is extracted
from the predicted field by Marching Cubes~\cite{lorensen1987marching} at
iso-level 0, followed by connected component filtering and five iterations of
Taubin smoothing~\cite{taubin1995signal}. Dice, the 95th-percentile Hausdorff
distance (HD95), and the mean surface distance (MSD) compare the voxelized mesh
with the annotation on the native CT grid. PelviSDF uses the VISTA3D crop of
Section~\ref{sec:method:inference}. The baseline is the same fine-tuned VISTA3D segmentation, scored through
the zero level set of its distance transform with the same procedure.

\begin{table}[htb]
  \caption{Reconstruction on the 11-case test set.
           Mean\,$\pm$\,std. HD95 and MSD in mm. The sacrum values include
           one case with failed VISTA3D localization.}
  \label{tab:recon}
  \centering
  \begin{tabular}{llccc}
    \toprule
    \textbf{Bone} & \textbf{Method} & \textbf{Dice}$\uparrow$ & \textbf{HD95}$\downarrow$
    & \textbf{MSD}$\downarrow$ \\
    \midrule
    \multirow{2}{*}{Sacrum}
      & VISTA3D\,+\,EDT & $0.928\pm0.052$ & $3.52\pm7.60$ & $0.70\pm0.76$ \\
      & PelviSDF        & $0.958\pm0.054$ & $3.78\pm7.68$ & $0.51\pm0.83$ \\
    \midrule
    \multirow{2}{*}{Right hip}
      & VISTA3D\,+\,EDT & $0.957\pm0.006$ & $1.10\pm0.09$ & $0.42\pm0.03$ \\
      & PelviSDF        & $0.985\pm0.004$ & $0.82\pm0.07$ & $0.17\pm0.04$ \\
    \midrule
    \multirow{2}{*}{Left hip}
      & VISTA3D\,+\,EDT & $0.957\pm0.004$ & $1.13\pm0.07$ & $0.44\pm0.02$ \\
      & PelviSDF        & $0.987\pm0.004$ & $0.79\pm0.01$ & $0.16\pm0.06$ \\
    \bottomrule
  \end{tabular}
\end{table}

PelviSDF improves Dice and MSD on every bone. Its higher sacrum HD95 comes
from a single under-segmented patient.
Replacing the predicted crop with the annotated one isolates the cost of the
localization stage. At the hips, all metrics remain almost unaffected. At the
sacrum, ten of eleven patients change in Dice by at most 0.002, and the one
patient in whom VISTA3D mislocalizes the sacrum drops from 0.973 to 0.800. Over
all patients, the predicted crop raises the mean sacrum HD95 from 1.49 to
3.78\,mm and MSD from 0.27 to 0.51\,mm. The cascade adds negligible error when
localization succeeds.

In ablations, removing the normal head mainly affects the sacrum, while deep
supervision and Taubin smoothing change Dice by less than 0.004 on every bone.

\subsection{Haptic Rendering Benchmark}\label{sec:exp:haptic}

\paragraph{Setup.}
Two fields are compared on the sacrum and both hips: PelviSDF and the
VISTA3D\,+\,EDT field, the signed Euclidean distance transform of the VISTA3D
segmentation at the native CT spacing. Each field is compared with a mesh of its
own zero level set, extracted by the same procedure (Marching Cubes, component
filtering, five Taubin iterations). This matched-surface design isolates the
query: accuracy is relative to each field's own surface, and accuracy against
the annotation is measured in Section~\ref{sec:exp:recon}. The probe follows six spiral paths around each bone at a constant 1\,mm
penetration, which gives about 20,000 contact samples per patient.

Three force computations run at each position: exact mesh search,
the same search through a BVH, and the field query. All share the same penalty
law~\cite{salisbury1995haptic} with stiffness $k = 0.5$\,N/mm and probe radius
$r_p = 5$\,mm, and differ only in how the distance and the direction are
obtained. Exact mesh search finds the closest triangle exhaustively,
$O(N_{\triangle})$ per query, and uses its flat normal. The same search
through an axis-aligned BVH~\cite{ericson2004collision}
returns the same triangle and the same force. The field is read by trilinear
interpolation, with the normal from the interpolated gradient by central
differences. All three run single-threaded in the same C++ application on an
AMD Ryzen 7 260 CPU.

For a probe center $\mathbf{p}_i$ with queried signed distance
$\phi(\mathbf{p}_i)$, penetration and force are
\begin{equation}
\delta_i=\max(0,r_p-\phi(\mathbf{p}_i)),\qquad
\mathbf{F}_i=k\,\delta_i\,\mathbf{n}(\mathbf{p}_i).
\label{eq:haptic_force}
\end{equation}

\paragraph{Results.}
Table~\ref{tab:haptic} reports the results for all test patients together. Relative to exact
mesh search on its own surface, PelviSDF deviates by 0.158\,N
(mean force, against a 0.5\,N nominal force at 1\,mm penetration) and
5.3$^\circ$ (mean angle), and takes 1.2\,$\mu$s instead of
4,987\,$\mu$s. That is 4,156$\times$ faster than exact mesh search and
21$\times$ faster than BVH search,
which needs 25.7\,$\mu$s. The BVH returns forces identical to the reference over all samples, so
this comparison concerns speed alone.

The two fields separate on direction, not on magnitude. The VISTA3D\,+\,EDT field deviates
by 0.201\,N against 0.158\,N, but by 17.8$^\circ$ against 5.3$^\circ$ in angle,
and the separation holds in every patient (per-patient means 16.36 to
18.68$^\circ$ against 4.68 to 7.39$^\circ$).
Force continuity separates the same way, with a 95th-percentile step of
0.045\,N against 0.079\,N.

\begin{table}[htb]
  \caption{Haptic benchmark over test patients, about 20,000 contact
           samples per patient. Each field is compared with exact
           mesh search on its own surface. Deviations are
           mean force and mean angle. $\Delta F$ is the 95th percentile of the
           force change between consecutive samples. Times are medians per query.}
  \label{tab:haptic}
  \centering
  \begin{tabular}{lcccc}
    \toprule
    \textbf{Force computation}
      & \textbf{Force [N]}$\downarrow$ & \textbf{Angle [$^\circ$]}$\downarrow$
      & \textbf{P95 $\Delta F$ [N]}$\downarrow$ & \textbf{Time [$\mu$s]}$\downarrow$ \\
    \midrule
    PelviSDF field                & $0.158$ & $5.32$  & $0.045$ & $1.2$ \\
    VISTA3D\,+\,EDT field         & $0.201$ & $17.77$ & $0.079$ & $1.7$ \\
    \midrule
    Exact mesh search             & ref.\   & ref.\   & $0.086$ & $4{,}987$ \\
    Exact mesh search, BVH        & $0.000$ & $0.00$  & $0.086$ & $25.7$ \\
    \bottomrule
  \end{tabular}
  \footnotetext{Reference rows are for the PelviSDF surface. On the VISTA3D\,+\,EDT surface
  exact mesh search needs 13,318\,$\mu$s, because that surface has about
  three times more triangles.}
\end{table}

\subsection{IS Corridor Planning Case Study}\label{sec:exp:corridor}

The predicted SDF volumes support geometric IS screw corridor planning without
conversion to meshes. Per-bone SDFs are first placed in a common CT coordinate
frame. Candidate screw trajectories are generated by sampling iliac entry points
and direction vectors within anatomical bounds. Each candidate is evaluated by
querying the SDF along the screw axis to estimate sacral and iliac clearance.
Trajectories are accepted only if the screw radius and safety constraints hold
along the relevant bone segments. The fixed engineering parameters are a 7.2\,mm
screw diameter, 2.0\,mm sacral safety margin, 5th-percentile clearance check,
10\,mm minimum iliac purchase, and 8\,mm maximum sacroiliac (SI) gap, the
distance along the axis between the iliac and the sacral segment. 

\begin{figure}[htb]
  \centering
  \includegraphics[width=0.48\textwidth]{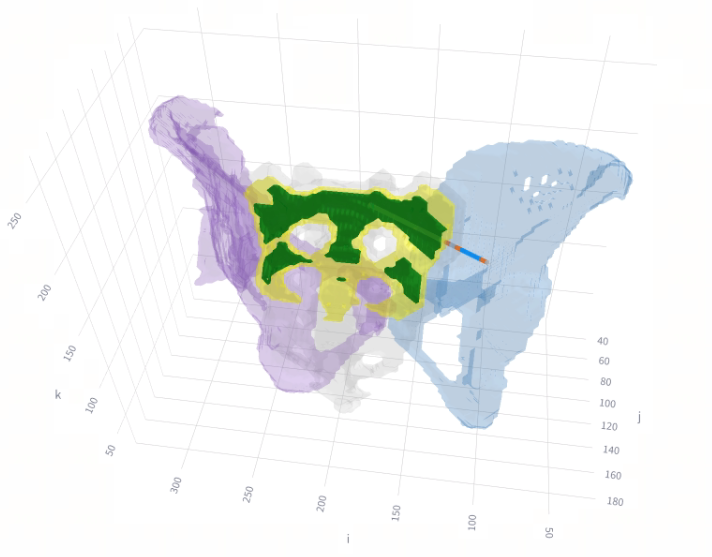}
  \hfill
  \includegraphics[width=0.48\textwidth]{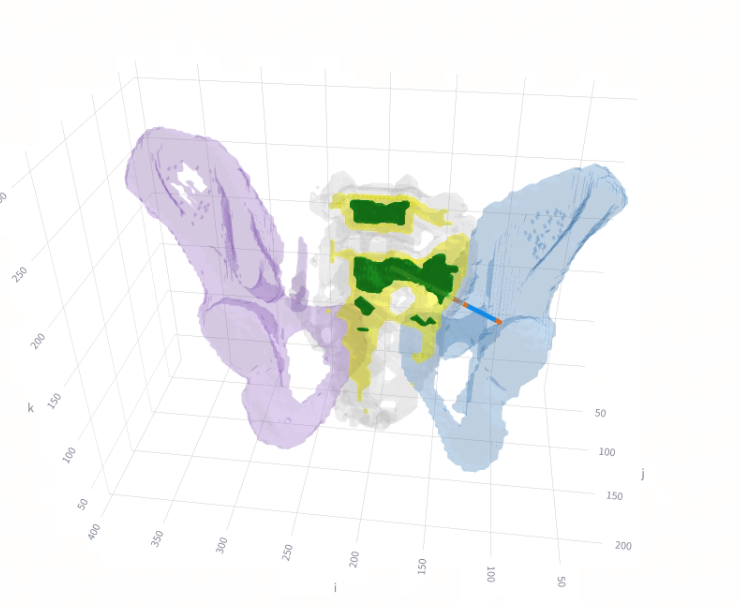}
  \caption{Representative corridor planning examples in the predicted SDF.
           Left: S1 corridor, through the first sacral vertebra. Right: S2
            corridor, through the second sacral vertebra.}
  \label{fig:corridor_examples}
\end{figure}

The corridor experiment is reported as a qualitative case study rather than a
population-level planning validation. Its purpose is to demonstrate that the
predicted SDF can be queried directly for trajectory-level clearance
measurements. The corridor search runs on both fields in all 11 test patients, 22 sides, and
is scored against the same search run on the annotated anatomy.
Figure~\ref{fig:corridor_examples} shows representative S1 and S2 examples. A
feasible corridor exists on 13 of the 22 sides of the annotated anatomy, and
both fields recover 7 of them. They differ on the 9 sides where the annotated
anatomy allows no corridor. VISTA3D\,+\,EDT accepts a corridor on 4 of those
sides, in 3 patients. PelviSDF accepts none. On the six feasible sides that
PelviSDF misses, its best candidate falls short of the required clearance by
0.2 to 1.9\,mm (sacral on all six sides, also iliac on three).

\section{Discussion}\label{sec:discussion}

The haptic benchmark shows that gradient queries on a predicted field are
accurate enough for force rendering. A mean angular deviation of 5.3$^\circ$
from exact mesh search indicates that the SDF gradient closely follows
the reference force direction, and a query of 1.2\,$\mu$s fits comfortably
within the budget of a 1\,kHz haptic loop. The field is 21$\times$ faster than
BVH search, and its cost stays constant,
which leaves headroom for tools sampled at many contact points.

The learned field also gives a better force direction than the distance
transform of the same segmentation (5.3$^\circ$ against 17.8$^\circ$), with a
similar force magnitude. The magnitude comes from the value of the field and the
direction from its gradient. A distance transform of a voxel mask keeps the
staircase shape of the mask, so its gradient changes direction abruptly from
voxel to voxel. PelviSDF is trained on the same kind of target, and we
attribute its smoother gradient to its eikonal and normal losses.

The corridor study shows why planning is more sensitive than haptic rendering. 
Millimeter-scale surface errors that are acceptable for force direction can decide whether a screw fits inside the narrow IS corridor, and this is where the two fields differ: both 
find 7 of 13 feasible corridors, but only VISTA3D\,+\,EDT accepts infeasible ones.

These results establish proof-of-concept feasibility, and four limitations bound
them. First, the 11-case test set supports
engineering feasibility rather than clinical validation. Second, the corridor
search is scored against the annotated anatomy, not against surgeon-planned
trajectories. Third, on the 14 metal scans, PelviSDF keeps its Dice advantage on the sacrum and
right hip, but its HD95 exceeds that of VISTA3D\,+\,EDT on every bone. Fourth,
the cascade is bounded by its
localization stage. The one patient whose VISTA3D sacrum localization failed is
also the worst reconstruction in the study. Future work will predict all three
bones with one standalone network, without a separate localization stage, and
evaluate corridors against surgeon-planned trajectories on a larger cohort.

\section{Conclusion}\label{sec:conclusion}

PelviSDF predicts patient-specific pelvic bone distance fields from clinical CT,
with a fine-tuned, then frozen, foundation-model encoder and a trainable decoder
placed after a segmentation that locates each bone. The predicted field answers a
haptic query in 1.2\,$\mu$s, 21$\times$ faster than BVH search, with a mean
angular deviation of 5.3$^\circ$ against 17.8$^\circ$ for VISTA3D\,+\,EDT, and
accepts no infeasible screw corridor. These results support the predicted SDF as
a shared representation that connects CT segmentation, haptic simulation, and
geometric surgical planning within one patient-specific field.

\section*{Declarations}

\textbf{Funding.} None.

\textbf{Competing interests.} The authors declare no competing interests.

\textbf{Ethics approval.} This study is a secondary analysis of the publicly
available, anonymized CTPelvic1K dataset, distributed through Zenodo under a
Creative Commons Attribution 4.0 International license. No new local ethics
approval was required.

\textbf{Consent to participate.} Not applicable. 

\textbf{Consent for publication.} Not applicable.

\textbf{Data availability.} The CTPelvic1K dataset is publicly available through
Zenodo~\cite{ctpelvic1kzenodo}.

\textbf{Author contributions.} Both authors contributed to the study
conception and design. I.S. implemented the method, performed the
experiments and analysis, and wrote the first draft of the manuscript.
K.M. supervised the work and revised the manuscript. Both authors read
and approved the final manuscript.

\bibliography{references}

\begin{thebibliography}{29}
\providecommand{\natexlab}[1]{#1}
\providecommand{\url}[1]{{#1}}
\providecommand{\urlprefix}{URL }
\providecommand{\doi}[1]{\url{https://doi.org/#1}}
\providecommand{\eprint}[2][]{\url{#2}}
 \bibcommenthead

\bibitem[{Azher et~al.(2024)Azher, Mills, He, Hyjazie, Tokuno, Quaiattini, and
  Harley}]{azher2024haptics}
Azher S, Mills A, He J, et~al (2024) Findings favor haptics feedback in virtual
  simulation surgical education: An updated systematic and scoping review.
  Surgical Innovation 31(3):331--341. \doi{10.1177/15533506241238263}

\bibitem[{Barbi{\v{c}} and James(2008)}]{barbic2008sixdof}
Barbi{\v{c}} J, James DL (2008) Six-{DoF} haptic rendering of contact between
  geometrically complex reduced deformable models. IEEE Transactions on Haptics
  1(1):39--52. \doi{10.1109/TOH.2008.1}

\bibitem[{Ericson(2004)}]{ericson2004collision}
Ericson C (2004) Real-Time Collision Detection. Morgan Kaufmann, San Francisco

\bibitem[{Esposito et~al.(2025)Esposito, Rebain, Onken, Li, and
  Aodha}]{esposito2025vesselsdf}
Esposito S, Rebain D, Onken A, et~al (2025) {VesselSDF}: Distance field priors
  for vascular network reconstruction. arXiv preprint
  \doi{10.48550/arXiv.2506.16556}

\bibitem[{Frisken et~al.(2000)Frisken, Perry, Rockwood, and
  Jones}]{frisken2000adf}
Frisken SF, Perry RN, Rockwood AP, et~al (2000) Adaptively sampled distance
  fields: A general representation of shape for computer graphics. In:
  Proceedings of the 27th Annual Conference on Computer Graphics and
  Interactive Techniques ({SIGGRAPH}), pp 249--254, \doi{10.1145/344779.344899}

\bibitem[{Goerres et~al.(2017)Goerres, Uneri, Jacobson, Ramsay, De~Silva,
  Ketcha, Han, Manbachi, Vogt, Kleinszig, Wolinsky, Osgood, and
  Siewerdsen}]{goerres2017planning}
Goerres J, Uneri A, Jacobson M, et~al (2017) Planning, guidance, and quality
  assurance of pelvic screw placement using deformable image registration.
  Physics in Medicine \& Biology 62(23):9018--9038.
  \doi{10.1088/1361-6560/aa954f}

\bibitem[{Han et~al.(2019)Han, Uneri, De~Silva, Ketcha, Goerres, Vogt,
  Kleinszig, Osgood, and Siewerdsen}]{han2019atlas}
Han R, Uneri A, De~Silva T, et~al (2019) Atlas-based automatic planning and
  {3D}--{2D} fluoroscopic guidance in pelvic trauma surgery. Physics in
  Medicine \& Biology 64(9):095022. \doi{10.1088/1361-6560/ab1456}

\bibitem[{He et~al.(2025)He, Guo, Tang, Myronenko, Nath, Xu, Yang, Zhao, Simon,
  Belue, Harmon, Turkbey, Xu, and Li}]{he2025vista3d}
He Y, Guo P, Tang Y, et~al (2025) {VISTA3D}: A unified segmentation foundation
  model for {3D} medical imaging. In: Proceedings of the {IEEE/CVF} Conference
  on Computer Vision and Pattern Recognition ({CVPR}), pp 20863--20873,
  \doi{10.1109/CVPR52734.2025.01943}

\bibitem[{Isensee et~al.(2021)Isensee, Jaeger, Kohl, Petersen, and
  Maier-Hein}]{isensee2021nnunet}
Isensee F, Jaeger PF, Kohl SAA, et~al (2021) {nnU-Net}: A self-configuring
  method for deep learning-based biomedical image segmentation. Nature Methods
  18:203--211. \doi{10.1038/s41592-020-01008-z}

\bibitem[{Kingma and Ba(2015)}]{kingma2015adam}
Kingma DP, Ba J (2015) Adam: A method for stochastic optimization. In:
  International Conference on Learning Representations ({ICLR}),
  \doi{10.48550/arXiv.1412.6980}

\bibitem[{Lee et~al.(2015)Lee, Xie, Gallagher, Zhang, and
  Tu}]{lee2015deeplysupervised}
Lee CY, Xie S, Gallagher P, et~al (2015) Deeply-supervised nets. In:
  Proceedings of the Eighteenth International Conference on Artificial
  Intelligence and Statistics ({AISTATS}), Proceedings of Machine Learning
  Research, vol~38. PMLR, pp 562--570,
  \urlprefix\url{https://proceedings.mlr.press/v38/lee15a.html}

\bibitem[{Liu et~al.(2020)Liu, Han, Du, Zhu, Li, Gu, Xiao, Li, Zhao, Xiao, Wu,
  and Zhou}]{ctpelvic1kzenodo}
Liu P, Han H, Du Y, et~al (2020) {CTPelvic1K} dataset.
  \doi{10.5281/zenodo.4588403},
  \urlprefix\url{https://zenodo.org/records/4588403}, {Creative Commons
  Attribution 4.0 International}

\bibitem[{Liu et~al.(2021)Liu, Han, Du, Zhu, Li, Gu, Xiao, Li, Zhao, Xiao, Wu,
  and Zhou}]{liu2021ctpelvic1k}
Liu P, Han H, Du Y, et~al (2021) Deep learning to segment pelvic bones:
  Large-scale {CT} datasets and baseline models. International Journal of
  Computer Assisted Radiology and Surgery 16(5):749--756.
  \doi{10.1007/s11548-021-02363-8}

\bibitem[{Liu et~al.(2023)Liu, Yibulayimu, Sang, Zhu, Wang, Zhao, and
  Wu}]{liu2023pelvic}
Liu Y, Yibulayimu S, Sang Y, et~al (2023) Pelvic fracture segmentation using a
  multi-scale distance-weighted neural network. In: Medical Image Computing and
  Computer Assisted Intervention -- {MICCAI} 2023, Lecture Notes in Computer
  Science, vol 14228. Springer Nature Switzerland, pp 312--321,
  \doi{10.1007/978-3-031-43996-4_30}

\bibitem[{Lorensen and Cline(1987)}]{lorensen1987marching}
Lorensen WE, Cline HE (1987) Marching cubes: A high resolution {3D} surface
  construction algorithm. ACM SIGGRAPH Computer Graphics 21(4):163--169.
  \doi{10.1145/37402.37422}

\bibitem[{McNeely et~al.(1999)McNeely, Puterbaugh, and
  Troy}]{mcneely1999voxelbased}
McNeely WA, Puterbaugh KD, Troy JJ (1999) Six degree-of-freedom haptic
  rendering using voxel sampling. In: Proceedings of the 26th Annual Conference
  on Computer Graphics and Interactive Techniques ({SIGGRAPH}), pp 401--408,
  \doi{10.1145/311535.311600}

\bibitem[{Mescheder et~al.(2019)Mescheder, Oechsle, Niemeyer, Nowozin, and
  Geiger}]{mescheder2019occupancy}
Mescheder L, Oechsle M, Niemeyer M, et~al (2019) Occupancy networks: Learning
  {3D} reconstruction in function space. In: Proceedings of the {IEEE/CVF}
  Conference on Computer Vision and Pattern Recognition ({CVPR}), pp
  4460--4470, \doi{10.1109/CVPR.2019.00459}

\bibitem[{Morris et~al.(2006)Morris, Sewell, Barbagli, Salisbury, Blevins, and
  Girod}]{morris2006visuohaptic}
Morris D, Sewell C, Barbagli F, et~al (2006) Visuohaptic simulation of bone
  surgery for training and evaluation. IEEE Computer Graphics and Applications
  26(6):48--57. \doi{10.1109/MCG.2006.140}

\bibitem[{Park et~al.(2019)Park, Florence, Straub, Newcombe, and
  Lovegrove}]{park2019deepsdf}
Park JJ, Florence P, Straub J, et~al (2019) {DeepSDF}: Learning continuous
  signed distance functions for shape representation. In: Proceedings of the
  {IEEE/CVF} Conference on Computer Vision and Pattern Recognition ({CVPR}), pp
  165--174, \doi{10.1109/CVPR.2019.00025}

\bibitem[{Ronneberger et~al.(2015)Ronneberger, Fischer, and
  Brox}]{ronneberger2015unet}
Ronneberger O, Fischer P, Brox T (2015) {U-Net}: Convolutional networks for
  biomedical image segmentation. In: Medical Image Computing and
  Computer-Assisted Intervention -- {MICCAI} 2015, Lecture Notes in Computer
  Science, vol 9351. Springer, Cham, pp 234--241,
  \doi{10.1007/978-3-319-24574-4_28}

\bibitem[{{Routt Jr.} et~al.(1997){Routt Jr.}, Simonian, and
  Mills}]{routt1997iliosacral}
{Routt Jr.} MLC, Simonian PT, Mills WJ (1997) Iliosacral screw fixation: Early
  complications of the percutaneous technique. Journal of Orthopaedic Trauma
  11(8):584--589. \doi{10.1097/00005131-199711000-00007}

\bibitem[{Salisbury et~al.(1995)Salisbury, Brock, Massie, Swarup, and
  Zilles}]{salisbury1995haptic}
Salisbury K, Brock D, Massie T, et~al (1995) Haptic rendering: Programming
  touch interaction with virtual objects. In: Proceedings of the {ACM}
  Symposium on Interactive {3D} Graphics ({I3D} 1995), pp 123--130,
  \doi{10.1145/199404.199426}

\bibitem[{Taubin(1995)}]{taubin1995signal}
Taubin G (1995) A signal processing approach to fair surface design. In:
  Proceedings of the 22nd Annual Conference on Computer Graphics and
  Interactive Techniques ({SIGGRAPH}), pp 351--358, \doi{10.1145/218380.218473}

\bibitem[{Trikha et~al.(2019)Trikha, Gaba, Kumar, Mittal, and
  Kumar}]{trikha2019safecorridor}
Trikha V, Gaba S, Kumar A, et~al (2019) Safe corridor for iliosacral and
  trans-sacral screw placement in {Indian} population: A preliminary {CT}-based
  anatomical study. Journal of Clinical Orthopaedics and Trauma 10(2):427--431.
  \doi{10.1016/j.jcot.2018.01.007}

\bibitem[{Vlachos and Moustakas(2024)}]{vlachos2024pandis}
Vlachos C, Moustakas K (2024) High-fidelity haptic rendering through implicit
  neural force representation. In: Haptics: Understanding Touch; Technology and
  Systems; Applications and Interaction. {EuroHaptics} 2024, Lecture Notes in
  Computer Science, vol 14768. Springer, Cham, pp 493--506,
  \doi{10.1007/978-3-031-70058-3_40}

\bibitem[{Wasserthal et~al.(2023)Wasserthal, Breit, Meyer, Pradella, Hinck,
  Sauter, Heye, Boll, Cyriac, Yang, Bach, and
  Segeroth}]{wasserthal2023totalsegmentator}
Wasserthal J, Breit HC, Meyer MT, et~al (2023) {TotalSegmentator}: Robust
  segmentation of 104 anatomic structures in {CT} images. Radiology: Artificial
  Intelligence 5(5):e230024. \doi{10.1148/ryai.230024}

\bibitem[{Xue et~al.(2020)Xue, Tang, Qiao, Gong, Yin, Qian, Huang, Fan, and
  Huang}]{xue2020shapeaware}
Xue Y, Tang H, Qiao Z, et~al (2020) Shape-aware organ segmentation by
  predicting signed distance maps. Proceedings of the AAAI Conference on
  Artificial Intelligence 34(07):12565--12572. \doi{10.1609/aaai.v34i07.6946}

\bibitem[{Zarin et~al.(2025)Zarin, Padoy, Dana, and
  Srivastav}]{zarin2025implmore}
Zarin F, Padoy N, Dana J, et~al (2025) End-to-end learning of multi-organ
  implicit surfaces from {3D} medical imaging data. arXiv preprint
  \doi{10.48550/arXiv.2509.12068}

\bibitem[{Zhao et~al.(2022)Zhao, Wang, Chen, Guan, and
  Wu}]{zhao2022preoperative}
Zhao P, Wang X, Chen X, et~al (2022) Preoperative {CT} simulation of iliosacral
  screws for treating unstable posterior pelvic ring injury. {BMC}
  Musculoskeletal Disorders 23:220. \doi{10.1186/s12891-022-05155-6}

\end{thebibliography}

\end{document}